\documentclass[letterpaper]{article} 
\usepackage[ccby]{aaai2027}
\usepackage[hyphens]{url}  
\usepackage{graphicx} 
\usepackage{natbib}  
\usepackage{caption} 
\usepackage{algorithm}
\usepackage{algorithmic}

\usepackage{newfloat}
\usepackage{listings}
\DeclareCaptionStyle{ruled}{labelfont=normalfont,labelsep=colon,strut=off} 
\floatstyle{ruled}
\newfloat{listing}{tb}{lst}{}
\floatname{listing}{Listing}

\usepackage{booktabs}
\usepackage{tikz}
\usetikzlibrary{shapes.geometric, arrows, positioning, arrows.meta,fit,automata}
\tikzset{
    -Latex,auto,node distance =1 cm and 1 cm,semithick,
    state/.style ={ellipse, draw, minimum width = 0.7 cm},
    point/.style = {circle, draw, inner sep=0.04cm,fill,node contents={}},
    bidirected/.style={Latex-Latex,dashed},
    el/.style = {inner sep=2pt, align=left, sloped}
}

\usepackage{amsfonts, amsmath}
\newcommand{\indep}{\perp \!\!\! \perp}
\title{AAAI Press Formatting Instructions \\for Authors Using \LaTeX{} --- A Guide}
\author{
    Written by AAAI Press Staff\textsuperscript{\rm 1}\thanks{With help from the AAAI Publications Committee.}\\
    AAAI Style Contributions by Peter Patel Schneider,
    Sunil Issar,\\
    J. Scott Penberthy,
    George Ferguson,
    Hans Guesgen,
    Francisco Cruz\equalcontrib\corresponding,
    Marc Pujol-Gonzalez\equalcontrib\corresponding
}
\affiliations{
    \textsuperscript{\rm 1}Association for the Advancement of Artificial Intelligence\\

    1101 Pennsylvania Ave, NW Suite 300\\
    Washington, DC 20004 USA\\
    proceedings-questions@aaai.org
}

\title{Benchmarking Causal Machine Learning for Heterogeneous Dose-Response in African Smallholder Agriculture }
\author {
    Diego Quintero\textsuperscript{\rm 1}  \corresponding,
    Vasileios Sitokonstantinou\textsuperscript{\rm 1},
    Ioannis N. Athanasiadis\textsuperscript{\rm 1}
}
\affiliations {
    \textsuperscript{\rm 1} Wageningen University \& Research, The Netherlands\\
    \{diego.quinteropuentes, vassilis.sitokonstantinou, ioannis.athanasiadis\}@wur.nl
}

\begin{document}

\maketitle

\begin{abstract}
Optimal fertilizer management is a major bottleneck for smallholder farmer productivity in Africa. Providing personalized recommendations requires understanding the fertilizer response for a given soil, which is fundamentally a heterogeneous dose-response problem. While causal machine learning (ML) can estimate these responses from observational data, its adoption is hindered by the inability to directly evaluate causal effect estimates. Consequently, the field relies on synthetic benchmark datasets to test causal dose-response methods; however, these existing synthetic benchmarks lack the socio-environmental complexity of real agricultural scenarios, thereby preventing realistic method evaluation. To address this gap, we present a domain-grounded semi-synthetic dataset with known individual nitrogen-response curves. Generated from real African on-farm samples using a process-based crop model and a causal generative model, this dataset serves as a realistic benchmark for dose-response estimation. We used this dataset to evaluate state-of-the-art dose-response methods using conventional error metrics and a decision-making metric that captures the economic regret of model recommendations. Coupling a causal generative method with a crop model generated samples that closely match the observed yield and fertilizer management distributions. The dose-response benchmarking revealed that while leading causal ML estimators most frequently minimize curve estimation error and achieve the lowest average economic regret, specialized causal architectures do not universally outperform predictive baselines, and lower curve error does not guarantee better decisions. Moreover, all evaluated models remain sensitive to positivity violations in low-support treatment regions.
\end{abstract}
\begin{links}
    \link{Code and Data}{https://github.com/WUR-AI/causal-n-response-benchmark}
\end{links}

\section{Introduction}

In smallholder farming systems, soil fertility management is identified as one of the highest-leverage interventions to improve productivity \citep{Mncube.2024, Awio.2022}. Because access to markets, technology, and labor is often limited, optimizing the dose and timing of fertilizer application is one of the few practical levers farmers can use to improve their productivity \citep{Chianu.2012}. Providing optimal, personalized fertilizer dose recommendations requires understanding how a specific field will respond to varying amounts of applied nutrients. Evaluating the crop yield response to different doses of an input is a heterogeneous dose-response problem, where the objective is to estimate treatment effects over a continuous treatment range \citep{addai.2022}.

Traditionally, fertilizer response curves have been derived from Randomized Controlled Trials (RCTs), which are the gold standard for generating causal evidence \citep{Olier2023-fr}. However, high implementation costs and limited external validity restrict the utility of RCTs across the highly heterogeneous smallholder systems of Sub-Saharan Africa \citep{GILLER2011191, Oyinbo2022831}. To leverage existing on-farm observational datasets, researchers have increasingly applied predictive ML for fertilizer response \citep{Asamoah2024-ku, Abera.2022}. Nonetheless, as the management-yield relationship in these systems is heavily influenced by socio-environmental confounding factors and predictive models rely primarily on correlational associations rather than cause-effect interactions, such efforts often result in models with low predictive power and poor overall performance \citep{VascoSilva.2023}. When models fail to provide actionable insights, farmers ultimately do not benefit from the data collected at their expense \citep{Hackfort.2021, Njuguna.2025, Mehrabi.2021}. 

Causal ML offers a framework to filter out confounding influences and recover the unbiased fertilizer response signal. Despite its potential to assess agricultural interventions, the widespread adoption of causal ML is hindered by the inability to validate causal estimates with real-world ground truth data. The field must build specialized benchmarks to evaluate these methods robustly \citep{Chu.2023, Chauhan.2025}. Currently, the evaluation of heterogeneous treatment estimators relies heavily on a limited set of synthetic benchmarks. As \citet{Cinelli.2025} notes, causal inference lacks widely accepted benchmarks and requires domain-grounded approaches from the physical and biological sciences to create proper evaluations. Furthermore, existing synthetic evaluations lack sufficient realism to encourage the adoption of causal ML in practice \citep{Poinsot.2025}. To advance the field, researchers must collaborate with domain experts to curate realistic benchmarks where counterfactuals can be inferred from real-world systems \citep{Curth.2021}.

To address this critical evaluation gap, we introduce a semi-synthetic dataset with known individual nitrogen-response curves. Built from real African smallholder on-farm data, it combines a process-based crop model to simulate biophysical responses with an expert-informed causal generative model to capture the socioeconomic and environmental interactions driving fertilizer decisions. Using this benchmark, we evaluate state-of-the-art dose-response estimators and analyze their behavior across varying levels of treatment support. Our results show that the proposed hybrid generative approach produces realistic semi-synthetic data faithful to the observed farm distribution. In our evaluation, although leading causal estimators most frequently achieve the lowest curve estimation error, specialized causal architectures do not universally outperform predictive baselines, and minimizing estimation error does not guarantee optimal economic utility. Furthermore, all evaluated models remain vulnerable to positivity violations in low-support treatment regions. By bridging algorithmic benchmarking and real-world agricultural decision-making, this work directly connects method developers to the pressing challenges of smallholder farmers, highlighting the potential of causal models to deliver actionable, personalized agronomic advice.

\section{Related Work}
\paragraph{Causal ML in agriculture.} The benefits of causal ML have been successfully demonstrated in broader agricultural applications, including the evaluation of digital farming advice \citep{Tsoumas.2023} and the assessment of crop management impacts on greenhouse gas emissions \citep{Wang.2025, Giannarakis.2026}. However, when using Causal ML for personalized management recommendations such as individualized pest or fertilizer recommendations, existing research has relied heavily on data collected through RCTs  rather than observational on-farm data \citep{Mulungu.2023, Kakimoto.2022}. A critical gap persists in the application and benchmarking of causal machine learning methods using real-world observational data to inform site-specific crop management decisions.

\paragraph{Causal dose-response estimation.} The ML community has rapidly developed various architectures to estimate dose-response curves. Approaches range from double debiased machine learning \citep{Colangelo.2020} and functional targeted regularization \citep{Nie.2021} to deep learning representations designed to balance confounders \citep{Schwab.2020, Zhu.2024}. Generative models, including Generative Adversarial Networks \citep{Bica.2020} and encoding frameworks \citep{Liu.2024}, have also been adapted for continuous interventions. Furthermore, recent work has explored conformal prediction for uncertainty quantification \citep{Schroder.2025} and applied dose-response networks to development aid allocation \citep{Kuzmanovic.2024}.

\paragraph{Filling the gap of domain-grounded benchmarks.} To bypass the unobservability of potential outcomes, researchers rely on a narrow set of semi-synthetic benchmarks derived from datasets like IHDP \citep{Hill.2011}, TCGA \citep{Weinstein.2013}, MIMIC-III \citep{Johnson.2016}, and Medicare PM2.5 \citep{ Wang.2026}. Generative models grounded on real observed data have already shown utility for binary treatment causal effect benchmarking \citep{Neal.2020, panayiotou.2026, Amad.2025}.  However, methods for continuous treatments are routinely evaluated by overlaying arbitrary confounding structures onto these observational features \citep{Bica.2020, Nie.2021, Schwab.2020, Zhu.2024}. These arbitrary data-generating processes often lack contextual realism and inadvertently favor specific methods, creating unfair baselines and hindering broader adoption \citep{Curth.2021, Poinsot.2025}. As \citet{Cinelli.2025} emphasizes, causal inference requires benchmarks grounded in the physical and biological sciences. Our work directly addresses this need by providing a bio-socioeconomically grounded benchmark tailored for continuous treatments.

\section{Building a Domain-Grounded Benchmark}
\subsection{Observational Data Foundation}
To build a realistic benchmark for estimating heterogeneous fertilizer responses, we ground our semi-synthetic data using actual on-farm surveys. The real observed data comes from the Farmer Management Based Advisory (Farmer-MBA) program \citep{farmerMBA}. In this initiative, extension workers visit farmers and systematically record data following a fixed protocol \citep{DELAUNE2025127764}. The farmer selects a specific field, the extension officer register the location using a GPS, and detailed data regarding the previous season's agronomic management, field conditions, and final yield is collected. For this benchmark, we focus on the maize crop management and outcome data from the 2023-2024 season in the Ruvuma and Songwe regions in the Southern Highlands of Tanzania. 
Because the farm survey reflect real human decisions, the fertilizer or nutrient dose is defined by factors that affect yield through other different means, such as the environmental offer at the field, and the farmer's capacity to invest in technology for production. Consequently, to provide a rigorous evaluation framework for causal ML, our generative process must simulate this socioeconomic and environmental confounding. 

\subsection{Simulating Socio-Environmental Confounding}
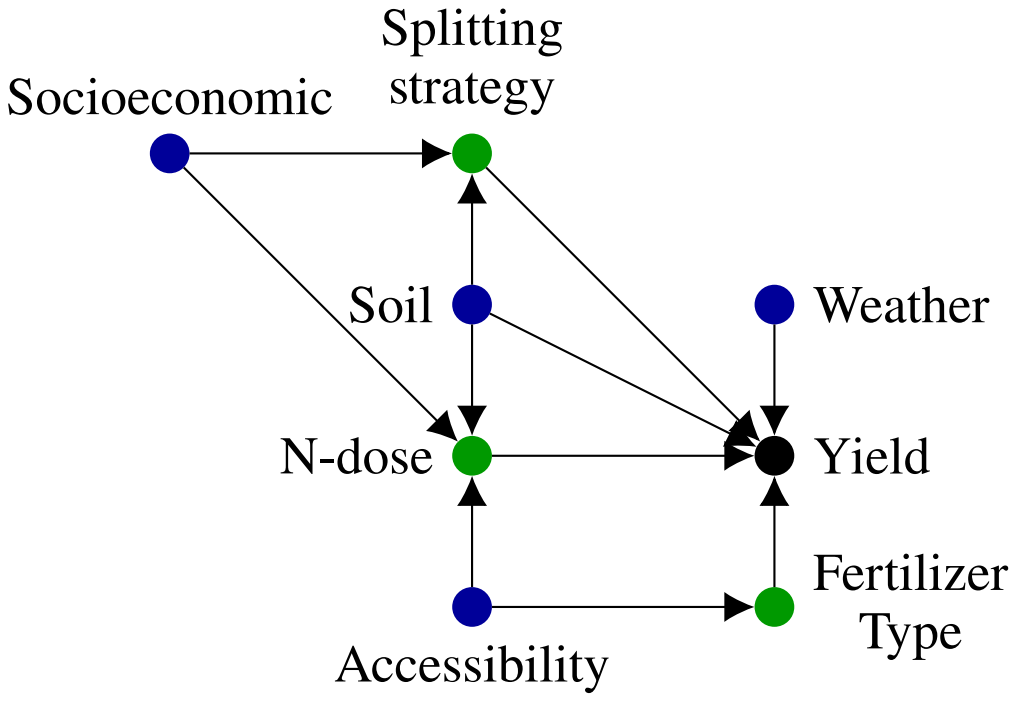
\begin{figure}[ht!]
    \centering
    \begin{tikzpicture}[
        >={Latex[length=2.0mm, width=2.0mm]},
        x=4cm, y=4cm,
        point/.style={circle, inner sep=2.5pt, fill=black, draw=black},
        every label/.style={align=center}
    ]
        \node[point, fill=green!60!black, draw=green!60!black, label=above:{Splitting\\strategy}] (splitting_strategy) at (0., 0.5) {};
        \node[point, fill=blue!60!black, draw=blue!60!black, label=left:{Soil}] (soil) at (0.0, 0.25) {};
        \node[point, fill=blue!60!black, draw=blue!60!black, label=above:{Socioeconomic}] (socioeconomic) at (-0.5, 0.5) {};
        \node[point, fill=blue!60!black, draw=blue!60!black, label=below:{Accessibility}] (distance) at (0.0, -0.25) {};
        \node[point, fill=green!60!black, draw=green!60!black, label=left:{N-dose}] (n_rate) at (0.0, 0.) {};
        \node[point, label=right:{Yield}] (yield) at (0.5, 0) {};
        \node[point, fill=blue!60!black, draw=blue!60!black, label=right:{Weather}] (weather) at (0.5, 0.25) {};
        \node[point, fill=green!60!black, draw=green!60!black, label=right:{Fertilizer\\Type}] (fertilizer_type) at (0.5, -0.25) {};

        \draw[->] (socioeconomic) -- (splitting_strategy);
        \draw[->] (socioeconomic) -- (n_rate);
        \draw[->] (soil) -- (n_rate);
        \draw[->] (soil) -- (yield);
        \draw[->] (soil) -- (splitting_strategy);
        \draw[->] (splitting_strategy) -- (yield);
        \draw[->] (distance) -- (n_rate);
        \draw[->] (distance) -- (fertilizer_type);
        \draw[->] (fertilizer_type) -- (yield);
        \draw[->] (n_rate) -- (yield);
        \draw[->] (weather) -- (yield);
    \end{tikzpicture}
    \caption{Causal DAG representing the key causal assumptions linking fertilizer management decisions to crop yield within the cropping system. Blue nodes are exogenous factors that are defined by the location of a field. Green nodes are the endogenous fertilizer management for a given field. Yield is the outcome and N-dose is the treatment.}
    \label{fig:scm-fertilizer}
\end{figure}

To model the complex interactions inherent of smallholder farming systems, we construct a structural generative model based on the Causal Generative Neural Network (CGNN) framework \citep{Goudet.2018}. We frame the data generation as a Structural Causal Model (SCM), where the joint distribution of observed variables is governed by functional assignments $X_j = f_{\phi_j}(PA_j, E_j)$, with $PA_j$ denoting the structural parents of node $X_j$ and $E_j$ representing exogenous noise. In the CGNN architecture, these functional assignments are approximated using sequential Multi-Layer Perceptrons (MLPs), while the causal relationships defining the structural parents are hardcoded according to a Directed Acyclic Graph (DAG), that in our case was derived from expert domain knowledge (Figure~\ref{fig:scm-fertilizer}) \citep{Duflo.2011, Marenya.2009, Chivenge.2022, Jayne.2013, farmerMBA}. In our formulation, the fertilizer management decisions are structurally determined by three key exogenous drivers: soil quality represented by physical and chemical parameters \citep{Hengl2021-lm}, socioeconomic context represented by spatial wealth indices \citep{Kamwoo.2022}, and field accessibility represented by a regional accessibility index \citep{Iablonovski.2024}. In this formulation, such exogenous drivers act as confounders between yield and nitrogen dose.

The exogenous variables driving the generative model are split into two classes: spatially explicit variables and independent noise. The first class correspond to the blue nodes in Figure~\ref{fig:scm-fertilizer}; it consists of variables that are retrieved directly from public spatial data products based on the field's geographic coordinates. We rely on geospatial proxies because the socioeconomic constraints dictating smallholder management have a strong spatial structure; a field's location is inextricably tied to infrastructure access, household wealth, and historical development patterns \citep{Rammelt.2017, Burke.2008}. Spatial proximity also dictates risk attitudes towards technology adoption \citep{Ambali.2021} and drives significant autocorrelation in agricultural technical efficiency \citep{Tirkaso.2022}. The second class, which is not shown in the DAG, consists of exogenous noise variables representing all unobserved determinants of management choices, such as a farmer's idiosyncratic preferences or personal circumstances. Following the original work by \citet{Goudet.2018}, this noise is drawn from a uniform distribution, $E_j \sim U(0,1)$. 

Our semi-synthetic fertilizer management generation follows a three-stage sampling pipeline. First, geographic coordinates, representing the location of a given field, are randomly sampled from the region's farming area alongside independent noise realizations. Second, values for the soil, socioeconomic, and accessibility factors at these coordinates are extracted from their respective spatial layers. Finally, these factors are propagated through the CGNN's sequential MLPs to generate the fertilizer management decisions. In a subsequent step, the generated fertilizer management and the field's environmental characteristics are passed as input to the crop model to simulate the yield outcome. 

We split the survey data into an 80/20 train/validation set and selected the generative model hyperparameters on this split. Full hyperparameter settings and model implementation details are provided in the extended version. 

\subsection{Simulating Yield Outcomes with a Crop Model}

To simulate the potential outcomes for our benchmark, we utilize the DSSAT-CERES-Maize crop model \citep{Hoogenboom.2019}. Crop process-based models are uniquely suited for benchmarking continuous causal effect estimators because they provide a controlled environment where all potential outcomes become fully observable. To generate the individual nitrogen-dose response curves, we first construct a digital environment for each field in the sample by retrieving local soil properties from the iSDA database \citep{Hengl2021-lm} and daily meteorological time series from AgERA5 \citep{agERA5}, then we conduct the biophysical simulations across a continuous grid of nitrogen rates to obtain the response curve. While the ML community has increasingly used crop models to train predictive emulators \citep{Johnston.2023}, deploying process-based models to evaluate causal inference methods is a novel approach, paralleling recent efforts that use physical systems like hydrological river routing to benchmark causal discovery algorithms \citep{Gideon.2025}.

We calibrated the crop model cultivar parameters on the same train split used for the generative model. Full calibration details and parameter settings are provided in the extended version.

\section{Methodology and Evaluation Framework}
\subsection{Problem Formulation}
We frame the nutrient response curve estimation as a continuous dose-response problem. We observe $n$ field units with socioeconomic and environmental characteristics $X \in \mathcal{X} \subset \mathbb{R}^p$,  a continuous nitrogen dose (treatment) $T \in \mathcal{T} \subset \mathbb{R}$, and a yield outcome $Y \in \mathcal{Y} \subset \mathbb{R}$.  We further let $\mathbf{X} \in \mathcal{X}^n \subset \mathbb{R}^{n\times p}$, $\mathbf{T} \in \mathcal{T}^{n} \subset \mathbb{R}^{n}$ and $\mathbf{Y} \in \mathcal{Y}^n \subset \mathbb{R}^{n}$ denote the observed baseline characteristics, nitrogen doses, and outcomes, respectively. Let $W \in \mathcal{W} \subseteq \mathbb{R}^q$ (where $q \leq p)$ denote the specific subset of features within $X$ that modulate the outcome response to treatment. Considering Rubin's potential outcomes framework \citep{rubin.1974}, for an observed unit $i$, there is a potential outcome $Y_i(t)$ when treatment $T_i=t$ is received. Under this setup, the causal estimand of interest is the heterogeneous dose response curve (HDRC):
\begin{equation}\label{eq:hdrc}
    \mu(t,w) = \mathbb{E}[Y(t)|W=w].
\end{equation}
Causal dose-response estimators rely on the three common observational causal inference assumptions \citep{Zhu.2024, Colangelo.2020, Bica.2020, Schroder.2025, Schwab.2020}:  (i) unconfoundedness dictates that the potential outcome is conditionally independent of the treatment assignment given the observed unit characteristics, $Y(t) \indep T | X$; (ii) the positivity assumption assumes that $0 < f(t|x)$ for $T=t$ and $X=x$, where $f$ is the conditional probability density function; (iii) the consistency assumption, $Y_i=Y_i(T_i)$, states that for a given treatment level $t$ we can only observe the single potential outcome corresponding to that level, i.e., there are no hidden variants or alternatives of the treatment for a given treatment level. 

\subsection{Experimental Design}
\subsubsection{Data generation}
As the Causal Generative Neural Network (CGNN) framework does not guarantee the identifiability of functional assignments \citep{Goudet.2018}, varying the network's weight initializations yields generative processes that preserve the same joint distribution, but with different approximations to the functional structural assignments. We leveraged this property to train 100 distinct generative models, each embedding unique confounding and treatment support patterns. This approach aligns with the ensemble-based evaluation recommended when using synthetic data for model evaluation \citep{vanBreugel.2023}. For each of the 100 generative instances, we sampled $n=1500$ units, intentionally reflecting the limited sample sizes typical of single-season agricultural surveys constrained by field logistics. 

The resulting benchmark dataset map directly to our predefined DAG. The observed baseline characteristics consist of 11 confounder variables representing the soil, socioeconomic, and accessibility factors, alongside 9 additional variables acting as structural ancestors to the final yield outcome. To facilitate the evaluation of heterogeneous treatment effects, we appended a categorical FAO soil textural classification, derived from the physical soil properties, to serve as the explicit heterogeneity modulator $W$ to define soil-specific dose-response curves. Two soil textural categories are present in the dataset, Medium and Fine; on average, 90\% of the samples are labeled in the first category. For every sampled unit $i$, the continuous ground-truth individual dose-response curve was extracted by executing the parameterized crop model across 12 equally spaced nitrogen doses spanning the unit's feasible treatment range. This process resulted in a comprehensive suite of 100 synthetic data instances, each containing samples $(\mathbf{X}, \mathbf{T}, \mathbf{Y})$ coupled with their ground-truth dose-response curves.

\subsubsection{Evaluated estimators}
To establish an initial benchmark, we evaluated three deep learning architectures for causally-grounded dose-response estimation: CRNet \citep{Zhu.2024} learns covariate representations regularized by a contrastive balancing loss to preserve prognostic information while mitigating treatment assignment bias; SCIGAN \citep{Bica.2020} uses an adversarial generative approach to synthesize counterfactual dose-response curves that, alongside factual data, train a downstream supervised inference network; and VCNet \citep{Nie.2021} parameterizes prediction head weights as continuous functions of the treatment level to maintain curve continuity, paired with functional targeted regularization for doubly robust estimation.


Alongside the deep learning estimators, we combined the Partially Linear Double Machine Learning approach \citep{Chernozhukov.2018} with a spline treatment parameterization for causal dose-response estimation. Because biological responses to fertilizer are fundamentally smooth and continuous, splines provide a flexible functional form to capture these non-linear dynamics. We evaluated two implementations of DML that differ in the specific machine learning model employed as nuisance functions: one using Random Forest (DML-RF), and one using Gradient Boosting (DML-GB). As non-causal baselines, we included a classic linear regression (OLS) and predictive ML baselines (RF and GB). The dose-response from predictive ML models was estimated using partial dependency, which is a common approach used on empirical fertilizer dose-response studies \citep{VascoSilva.2023, Asamoah2024-ku, Abera.2022}. The OLS baseline used the same spline treatment parameterization as the DML estimators.

Hyperparameters for the models were selected using grid search on the original observed data. For the deep learning methods an 80/20 train/val split was used. For the RF and GB nuisance models we adopted the full-sample cross-fitting strategy recommended for DML estimation \citep{Bach.2024}. The predictive ML baselines used hyperparameters identical to the nuisance models of DML; this allows to discard differences on model hyperparamters and focus on estimation mechanics.

A valid adjustment set comprising only the confounders and the ancestors of the outcome only was used as features for all the evaluated estimators. As all the models use the same features, the difference in results can be attributed to estimation mechanics and not to potentially omitted confounders.
 
\subsubsection{Evaluation metrics}
We evaluated the statistical accuracy of the estimated heterogeneous response curves using the Mean Integrated Squared Error (MISE). Because the heterogeneity factor $W \in \mathcal{W}$ represents categorical soil types, we calculated and report the metrics for each soil type, along with the global metrics for the whole sample. For a given soil type $w$, the MISE quantifies the deviation of the estimated curve $\hat{\mu}(t, w)$ from the true dose-response curve $\mu(t, w)$ across the continuous treatment space $\mathcal{T}$, defined formally as $\text{MISE}(w) = \int_{\mathcal{T}} (\hat{\mu}(t, w) - \mu(t, w))^2 dt$. As the crop model dose-response is defined for a limited set of points in the curve, the MISE is numerically approximated. Considering that a model should ultimately be judged by the real-world decisions it enables rather than its statistical error alone, we quantified the practical utility of the estimators by defining a decision-making metric that measures the economic regret at the individual unit level. Let $P_c$ denote the unit price of the crop and $P_f$ denote the unit price of the nutrient (nitrogen). For a given individual unit $i$, the true profit function across the continuous treatment space $\mathcal{T}$ is given by $\pi_i(t) = P_cY_i(t) - P_ft$. The model's estimated profit function for that same unit is $\hat{\pi}_i(t) = P_c\hat{\mu}(t, W_i) - P_ft$. The optimal dose recommended by the model is $\hat{t}^*_i = \arg\max_{t \in \mathcal{T}} \hat{\pi}_i(t)$, whereas the actual true optimal dose is $t^*_i = \arg\max_{t \in \mathcal{T}} \pi_i(t)$. The individual economic regret, representing the percentage of profit lost when applying the model's recommendation instead of the true optimum, is formally defined as:
\begin{equation}
\text{Regret}_i = \frac{\pi_i(t^*_{i}) - \pi_i(\hat{t}^*_{i})}{\pi_i(t^*_i)} \times 100,
\end{equation}
where $\pi_i(t^*_i) > 0$. To report this decision-making metric per soil type, we calculate the average economic regret across all individual units belonging to the specific soil group. For our assessment we utilize the average Urea fertilizer price in 2024 reported by the Tanzania Fertilizer Regulatory Authority, and the average Maize price in the first half of 2024 reported by the Famine Early Warning Systems Network (FEWSNET).  We report all final evaluation metrics as the average over the 100 synthetic data instances.

To analyze how violations of the positivity assumption influence estimator performance, following \citet{Bao.2026}, we compute the non-overlap ratio for each generated dataset instance. The non-overlap ratio summarizes, at the population level, the extent to which candidate continuous intervention values fall outside the conditional support region defined by the practical support of the observed covariates, effectively quantifying practical positivity violations.

\section{Results and Discussion}
\subsection{Domain-grounded Semi-synthetic Dose-response Dataset}
\begin{figure}[h!]
    \centering
    \includegraphics[scale=1]{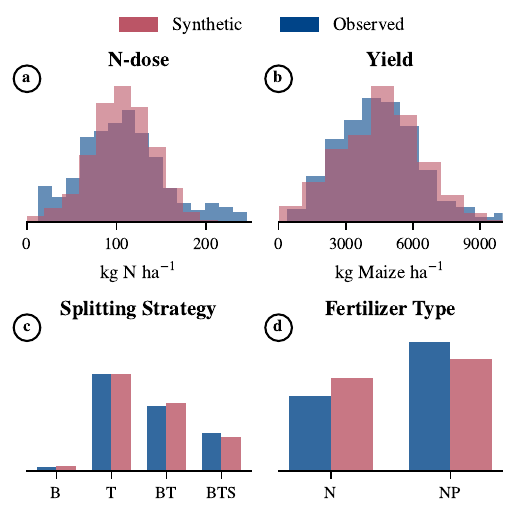}
    \caption{Marginal distributions of fertilizer management and yield for the generated synthetic data, and the observed data. Synthetic distributions include samples pooled across all synthetic instances. The observed distributions include only samples from the test subset, which was not used for generative model training and crop model calibration. For splitting strategy (c), B: only basal, T: only top, BT: basal and single top, and BTS: basal and more than one top.}
    \label{fig:obs_sim_dist}
\end{figure}

Coupling the CGNN with the crop model generates synthetic management and yield distributions that closely align with the observed data (Figure~\ref{fig:obs_sim_dist}). Specifically, observed versus synthetic summary statistics (mean $\pm$ SD) are $107 \pm 48$ versus $106 \pm 35$ kg N ha$^{-1}$ for nitrogen dose, and $3954 \pm 1570$ versus $4398 \pm 1784$ kg maize ha$^{-1}$ for yield. The average ground-truth nitrogen response was consistent across all synthetic instances (Figure~\ref{fig:curves_example}), reflecting the stability of the generated environmental and baseline management distributions.

\subsection{Dose-response Estimation and Decision-Making Performance}

\begin{figure}[H]
    \centering
    \includegraphics[scale=1]{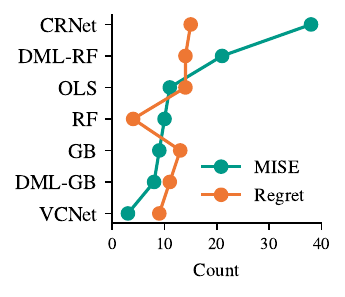}
    \caption{Count of instances where a model achieved the best global score. CRNet and DML-RF achieved the best MISE in most cases. MISE rank is not strongly correlated with Regret rank.}
    \label{fig:ranks}
\end{figure}

We evaluated the estimators on nitrogen dose-response curve estimation and fertilizer decision-making. Table~\ref{tab:metrics_results} summarizes the average metrics for the two soil groups, showing no clear general divide between causal and non-causal estimators. While DML-RF achieves the lowest average regret on both soils and the lowest medium-soil MISE, GB remains competitive and achieves the lowest fine-soil MISE. However, analyzing model rankings across synthetic instances (Figure~\ref{fig:ranks}) shows that CRNet and DML-RF are the most frequent top performers in curve estimation, achieving the lowest MISE in 59\% of instances (38 and 21 runs, respectively), whereas top regret rankings are more evenly split across CRNet, DML-RF, OLS, and GB.

\begin{table*}
    \centering
    \begin{tabular}{ccccc}\toprule
         &  \multicolumn{2}{c}{MISE $\downarrow$ ($\times 10^8$)}&  \multicolumn{2}{c}{Regret $\downarrow$ (\%)}\\
 Model& Medium& Fine& Medium& Fine\\\midrule
        CRNet & 1.26±1.55 & 2.16±2.53 & 10.73±16.14 & 12.19±11.66 \\
        VCNet & 6.26±14.24 & 20.09±51.07 & 10.61±14.56 & 9.39±9.29 \\
        SCIGAN & 3.08±0.80 & 1.34±0.56 & 72.76±8.48 & 37.84±5.63 \\
        DML-RF & \textbf{1.08±0.68} & 0.89±0.98 & \textbf{8.32±13.43} & \textbf{7.91±7.31} \\
        DML-GB & 1.50±0.81 & 1.05±1.31 & 12.56±17.99 & 9.24±8.70 \\ 
        OLS & 5.55±15.25 & 59890±342400 & 12.34±19.74 & 16.18±14.42 \\ 
        RF & 1.78±1.16 & 0.94±0.58 & 33.09±31.51 & 26.43±15.38 \\
        GB & 1.37±0.79 & \textbf{0.64±0.40} & 11.72±17.44 & 11.85±12.51 \\
        \bottomrule
    \end{tabular}
    \caption{Mean and standard deviation of MISE and Economic Regret of the models for the two soil textural categories}
    \label{tab:metrics_results}
\end{table*}

\begin{figure*}[h!]
    \centering
    \includegraphics[scale=1]{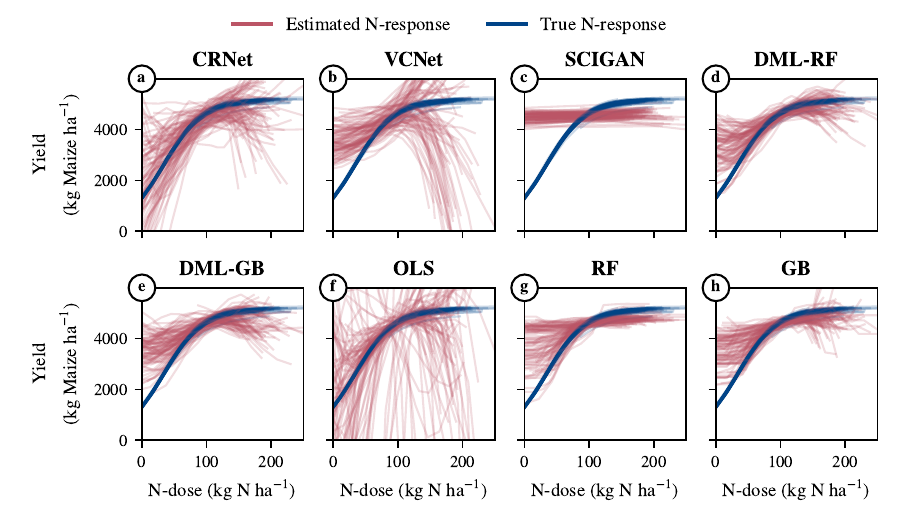}
    \caption{Average nitrogen-response curves estimated by the different methods compared to the ground-truth nitrogen response for each of the synthetic instances.}
    \label{fig:curves_example}
\end{figure*}

Interestingly, our results in Figure~\ref{fig:ranks} highlight that a lower statistical error does not always translate to a better downstream decision. For example, while CRNet achieves the lowest MISE in 38\% of the instances, it only delivers the lowest regret in 15\%. Across all evaluated instances, 77\% of the time the best model in terms of error was not the best in terms of economic regret. This disconnect occurs because MISE evaluates the global fit across the entire treatment range, whereas the economic regret depends entirely on accurately identifying the local minimum. This underscores the necessity of benchmarking models not only by their statistical performance metrics, but also by their capacity to support better real-world decisions.

Figure~\ref{fig:curves_example} illustrates the estimated versus true average nitrogen dose-response curves across all 100 synthetic instances, clarifying the metric patterns in Table~\ref{tab:metrics_results}. Across all methods, estimates are most accurate in the well-supported 50 to 150 kg N ha$^{-1}$ range, whereas all models except CRNet consistently overestimate yield near 0 kg N ha$^{-1}$, where observational data are sparse. CRNet, DML-RF, DML-GB, and GB best capture the true yield plateau, explaining their strong decision-making performance. In contrast, VCNet and OLS track the central response reasonably well but exhibit severe boundary divergence at low and high doses, which drives their inflated MISE. Finally, RF produces nearly flat response curves in several instances, while SCIGAN fails to recover any variation in the response, reflecting the known limitation of adversarial methods under limited sample size \citep{Bica.2020}.

\subsection{Sensitivity to Positivity Violations}

\begin{figure}[ht!]
\centering
\includegraphics[scale=1]{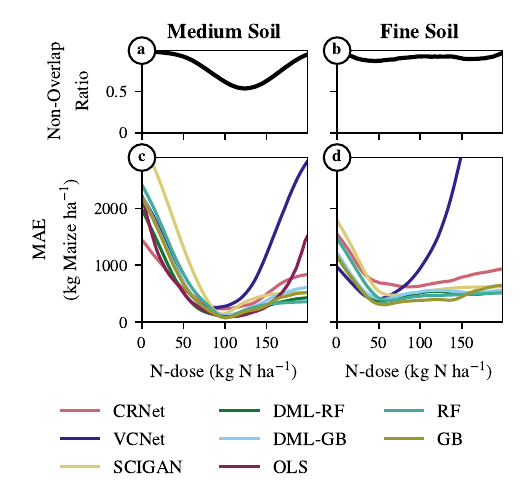} 
\caption{The error (c, d) is lower in areas of better support. The Non-overlap ratio (a, b) is shown to identify the high and low support areas.}
\label{fig:error_vs_dose}
\end{figure}

Local estimation error of all evaluated models is heavily influenced by the level of data support across the continuous treatment range. As shown in Figure~\ref{fig:error_vs_dose}, regions with severe positivity violations (high treatment non-overlap ratios) exhibit significant error spikes across all methods. Because farmers typically operate close to their perceived optimal dosage, errors in unsupported regions do not always degrade recommended decisions. However, severe deviations at low-support boundaries can still trigger detrimental policy choices. For example, overestimating yield at unsupported low doses flattens the estimated response, as seen for several RF instances in Figure~\ref{fig:curves_example}g, misleading decision-makers into recommending suboptimal, low application rates. Restricting fertilizer decisions to the better-supported treatment range reduces average global regret by 49\% on average across all models (Table~\ref{tab:metrics_support}), a constraint that also aligns with practical crop management since unsupported doses are rare precisely because they are agronomically non-optimal.

\subsection{Implications for Prescriptive Agriculture}
Our findings offer a nuanced perspective on transitioning from predictive to causal approaches in prescriptive agriculture. Because all evaluated models condition on a valid backdoor adjustment set, the predictive baselines operate as S-learners; thus, all evaluated methods were causal in terms of identification, and estimation mechanics drove performance differences. Under valid identification and unconfoundedness, flexible non-specialized models such as GB can remained highly competitive. Nevertheless, specialized causal architectures such as CRNet and DML-RF generally captured the dose-response curve more accurately across instances, underscoring the importance of rigorous model selection. Equally critical is evaluating how practical assumption violations, particularly positivity violations, affect estimator stability and downstream decision quality. Grounding causal graphs in domain knowledge from scientists, farmers, and stakeholders ensures valid identification and local relevance, while integrating these models into digital advisory systems would enable feedback loops that continuously refine localized agronomic guidance.


\begin{table}
    \centering
    \begin{tabular}{ccc}\toprule
        & \multicolumn{2}{c}{Regret $\downarrow$ (\%)} \\
        Model & Full range & Supported range \\ \midrule
        CRNet & 10.89±15.05 & 5.47±4.39 \\
        VCNet & 10.48±13.40 & 6.41±5.43 \\
        SCIGAN & 68.81±8.08 & 29.08±9.94 \\
        DML-RF & \textbf{8.28±12.33} & \textbf{4.47±2.14} \\
        DML-GB & 12.18±16.39 & 6.57±5.99 \\
        OLS & 12.81±17.67 & 4.72±2.31 \\ 
        RF & 32.34±29.02 & 15.36±13.93 \\
        GB & 11.71±15.99 & 6.37±4.84 \\
        \bottomrule
    \end{tabular}
    \caption{Global Regret metric when making the decision considering the response in the full treatment range and only the well supported range.}
    \label{tab:metrics_support}
\end{table}

\subsection{Limitations and Future Work}
While this benchmark advances realistic evaluation of causal dose-response estimation for smallholder agriculture, this study presents several limitations that motivate future work. First, real-world crop management decisions are multi-dimensional, involving application split strategies and fertilizer types alongside the continuous dose. This multi-dimensionality can introduce hidden treatment variants, violating the strict consistency assumption. By addressing the specific management variants through treatment heterogeneity, the underlying variability in how the intervention is carried out is accounted for \citep{Rehkopf.2016}, and treatment variation could be considered irrelevant \citep{eisenbergguyot.2025}. Second, we assume a simplified static causal graph, whereas actual fertilizer decisions could be dynamically updated as the growing season progresses; generating datasets that follow a dynamic treatment regime to evaluate method robustness against the static DAG assumption is a relevant next step. Third, nitrogen response curves inherently exhibit a smooth, continuous shape with diminishing returns. This characteristic restricts the direct applicability of the proposed benchmark to problems with similar response dynamics. Furthermore, it may inadvertently bias the evaluation in favor of estimators that structurally impose such smooth functional forms.

Because farmers naturally avoid extreme or unprofitable management practices, positivity violations will always persist in real-world agricultural survey data, making the development of robust dose-response estimators an ongoing priority. One promising direction is to embed agronomic inductive biases directly into causal models, such as enforcing monotonicity or diminishing returns to constrain curve behavior in sparse regions. Another avenue is data fusion, combining observational farm surveys with randomized controlled trials or agronomic field experiments from comparable contexts to anchor estimates at low-support doses. Finally, hybrid approaches that integrate process-based crop models can provide mechanistic priors or regularization where empirical support is absent. Advancing these domain-informed strategies will be essential for translating observational agricultural data into reliable, actionable fertilizer recommendations.

Unobserved confounding remains a persistent challenge on practice. While we don't analyze the the sensitivity to omitted confounders in this work, our framework provides a controlled environment to empirically test estimator robustness when key confounders are intentionally omitted. Moving forward, these causal methods must be integrated into existing farmer advisory platforms, where continuous data collection can iteratively improve the models and the true economic value of causal-driven advice can be proven empirically in the field.

\section{Conclusion}
This work addresses a critical evaluation bottleneck in causal machine learning and a pressing challenge in African smallholder farming by introducing a domain-grounded semi-synthetic dataset for continuous heterogeneous dose-response estimation. Using nitrogen fertilizer response as the core application, we couple a process-based crop model with a structural causal generative model to deliver a testing environment that captures the complex confounding mechanisms, sample imbalances, and sparse treatment support inherent to real-world observational data. Our hybrid generative approach generates realistic synthetic data faithful to the observed farm distribution. Evaluating state-of-the-art heterogeneous dose-response estimators on the generated data reveals that although leading causal architectures most frequently achieve the lowest curve estimation error, they do not universally outperform strong predictive ML baselines under valid identification. Ultimately, minimizing statistical error does not guarantee optimal economic utility, and all evaluated models remain vulnerable to positivity violations in low-support treatment regions. Suboptimal fertilizer management remains one of the primary bottlenecks for agricultural production in Africa; thus, this domain-grounded dataset is a vital step toward deploying machine learning for actionable, personalized agronomic advice that directly supports smallholder development. By establishing this dataset as a standard benchmark, the agricultural development community directly benefits from having the broader artificial intelligence community test and refine state-of-the-art methods on a problem of critical real-world relevance. Finally, this work provides a valuable blueprint for benchmarking continuous treatment estimators, offering a transferable problem for other high-stakes domains, such as personalized medicine, economics, and public policy, where reliable and unconfounded decision-making is paramount.

\section*{Acknowledgments}
We thank Jens A. Andersson for providing access to the farm data and for his valuable feedback on our understanding of the smallholder system. This work was funded by the Wageningen Global Sustainability Programme \textit{Food Security Intelligence}. 


\renewcommand{\thesection}{\Alph{section}}
\renewcommand{\thefigure}{A\arabic{figure}}
\renewcommand{\thetable}{A\arabic{table}}
\setcounter{figure}{0} 
\setcounter{table}{0}  
\section*{Supplementary Material}
\setcounter{secnumdepth}{1}
\section{Causal Generative Model Implementation} 

To simulate the structural causal relationships that drive the fertilizer management decision, we implement a Causal Generative Neural Network \citep[CGNN]{Goudet.2018}. This neural network architecture maps the exogenous inputs (soil, socioeconomic, and accessibility factors) to the endogenous management decisions (splitting strategy, nitrogen rate, and fertilizer type) in a strict topological order defined by the expert-guided Directed Acyclic Graph (DAG). The original CGNN implementation considers only continuous variables. In our case, two of the fertilizer decisions are represented as a binary and a categorical variables. Therefore, to facilitate the gradient estimation and backpropagation, we implement straight-through estimators for the non-continuous variables. For splitting strategy, Gumbel-Softmax straight-through relaxation with a temperature of 1.0 is utilized during training \citep{jang.2017}. For the fertilizer type, we apply a threshold function with straight-through gradient flow \citep{bengio.2013}. Therefore, the structural equations for the fertilizer management nodes (treatment) in the causal graph are formulated in the Neural Network architecture as: 
\begin{align*}
    T_{\text{Split}} &= \text{one\_hot}(\text{argmax}(\mathbf{v}_1)) \\
    &+ \sigma_{\text{soft}}(\mathbf{v}_1/\tau) - \operatorname{sg}[\sigma_{\text{soft}}(\mathbf{v}_1/\tau)] ,\\
    T_{\text{Type}} &=  \mathbb{I}(\mathbf{v}_2 >0) + \sigma(\mathbf{v}_2) - \operatorname{sg}[\sigma(\mathbf{v}_2)] ,\\
    T_{\text{N-dose}} &= 300.0 \cdot \sigma(f_{\phi_3}(\mathbf{X}_{\text{Soil}}, \mathbf{X}_{\text{Socio}}, \mathbf{X}_{\text{Access}}, \mathbf{E}_{\text{N-dose}})),
\end{align*} 
where $\mathbf{v}_{1}=f_{\phi_1}(\mathbf{X}_{\text{Soil}}, \mathbf{X}_{\text{Socio}}, \mathbf{E}_{\text{Split}})$, $\mathbf{v}_2 = f_{\phi_2}(\mathbf{X}_{\text{Access}}, \mathbf{E}_{\text{Type}})$, $\mathbb{I}(\cdot)$ is the indicator function, $\operatorname{sg}[\cdot]$ is the stop-gradient operator, $\sigma(\cdot)$ and $\sigma_{\text{soft}}(\cdot)$ denote the standard sigmoid and softmax activation functions respectively, $\tau$ is the Gumbel-Softmax temperature parameter, and $f_{\phi_k}$ represents the corresponding Multi-Layer Perceptron (MLP) with parameters $\phi_k$. The scalar $300.0$ scales the sigmoid output to bound the generated nitrogen dose to a realistic range of $[0, 300]$ kg N/ha, preventing numerical gradient saturation in the downstream Maximum Mean Discrepancy (MMD) kernel calculations. 

The MLPs consists of two hidden layers of size 64, each followed by a Rectified Linear Unit (ReLU) activation. Input features and independent exogenous noise variables drawn from a standard uniform distribution are concatenated at the input layer of each network.

The joint distribution of the generated target variables is optimized against the observed distribution using the Maximum Mean Discrepancy (MMD) loss. In the loss formulation, generated and observed variables are Z-score normalized using the mean and standard deviation of each batch to align variable scales. Each variable is scaled by a weight factor of $1/\sqrt{d}$, where $d$ is the dimensionality of the variable, to equalize variable contributions to the joint discrepancy. The joint MMD loss for a batch of size $B$ is defined as: 
\begin{align*}
    \mathcal{L}_{\text{MMD}}(\hat{\mathbf{T}}, \mathbf{T}) &= \frac{1}{B^2} \sum_{i,j=1}^B k(\hat{\mathbf{T}}_i, \hat{\mathbf{T}}_j) \\
    &- \frac{2}{B^2} \sum_{i,j=1}^B k(\hat{\mathbf{T}}_i, \mathbf{T}_j) + \frac{1}{B^2} \sum_{i,j=1}^B k(\mathbf{T}_i, \mathbf{T}_j) ,
\end{align*}
where $\mathbf{T}$ and $\hat{\mathbf{T}}$ represent the normalized observed and generated variable vectors, and $k(\cdot, \cdot)$ is a multi-scale Radial Basis Function (RBF) kernel:
\begin{equation*} 
    k(\mathbf{u}, \mathbf{v}) = \sum_{\sigma \in \Sigma} \exp\left( - \frac{\|\mathbf{u} - \mathbf{v}\|_2^2}{2\sigma^2} \right) ,
\end{equation*}
with the scale parameters set to $\Sigma = \{0.1, 0.5, 1.0, 2.0, 5.0, 10.0\}$.

The model parameters are optimized using the Adam optimizer. The specific hyperparameter configuration of our CGNN model is detailed in Table~\ref{tab:hyperparameters}. The data contains 1791 samples, with 80\% allocated for training and the remaining 20\% for validation and testing. This data partition remains identical across all trained instances. During the training of each generative model instance $n$, the random seed is set to $n$. This same seeding strategy is applied to all downstream generative tasks that involve randomness.

\begin{table}[h] 
    \centering \caption{Hyperparameter settings and network parameters for the CGNN implementation.} \label{tab:hyperparameters} 
    \begin{tabular}{p{1.8cm}lp{4cm}} 
        \hline \textbf{Parameter} & \textbf{Value} & \textbf{Description} \\ \hline 
        \raggedright Hidden Dimension & 64 & Dimensionality of neural network hidden layers \\
        \raggedright Gumbel Temperature& 1.0 & Relaxation temperature for Gumbel-Softmax \\
        \raggedright Batch Size & 256 & Size of training batches \\
        \raggedright Learning Rate & $3 \times 10^{-4}$ & Initial learning rate of the Adam optimizer \\
        \raggedright Weight Decay & $10^{-5}$ & L2 regularization strength \\
    \hline \end{tabular} 
\end{table}

\renewcommand{\thefigure}{B\arabic{figure}}
\renewcommand{\thetable}{B\arabic{table}}
\setcounter{figure}{0} 
\setcounter{table}{0}  

\section{Crop model Calibration}
We simulate the crop growth and development using the DSSAT-CERES-Maize crop model. Crop models require four primary inputs that represent different components the cropping system: soil, weather, management, and the specific planted cultivar. While the first three are known in our setup, the exact maize cultivar planted by each farmer is unrecorded. Furthermore, even if this information were available, local varieties are rarely parameterized. Because cultivar parameters dictate critical factors like phenological development and yield potential, we address this uncertainty by modeling the regional cultivars as a probability distribution \citep{Quintero.2025}. Consequently, the objective of our crop model calibration is to identify the cultivar distribution that best reproduces observed yields, given the known soil, weather, and management conditions. 

To account for possible influential inaccuracies in the soil input data and fertilizer response processes in the model, we also calibrate the the Soil fertility factor parameter ($\text{SLPF}$) \citep{Machado.2026}. This parameter takes values between 0 and 1, and it represents the crop nutrition factors that can limit crop growth and development but are not simulated by the model \citep{Hoogenboom.2019}.

We formulate the calibration of the Cultivar distribution and SLPF parameter as a optimization problem solved via Bayesian Optimization with Gaussian Process surrogate models. 

\subsection{Cultivar Space Representation and Sampling}
Maize cultivars are characterized in a 2-Dimensional standardized space defined by their average potential yield ($Y_p$) and average time to harvest ($L_p$). These features are standardized using sample level parameters:
\begin{equation*}
    z_y = \frac{Y_p - \mu_{Y}}{\sigma_{Y}}, \quad z_l = \frac{L_p - \mu_{L}}{\sigma_{L}}
\end{equation*}
We model the distribution of cultivars grown across farms as a bivariate normal distribution $\mathcal{N}(\mu, \Sigma)$ in this standardized space, where:
\begin{equation*}
    \mu = \begin{bmatrix} \mu_{\text{yield}} \\ \mu_{\text{los}} \end{bmatrix}, \quad
    \Sigma = \begin{bmatrix} \sigma_{\text{yield}}^2 & \rho \sigma_{\text{yield}} \sigma_{\text{los}} \\ \rho \sigma_{\text{yield}} \sigma_{\text{los}} & \sigma_{\text{los}}^2 \end{bmatrix}
\end{equation*}
For each simulation field task, a coordinate is sampled from $\mathcal{N}(\mu, \Sigma)$ and mapped to the nearest real cultivar in the DSSAT cultivar catalog using a $K$-Dimensional Tree lookup.

\subsection{Discrepancy Metric and Objective Function}

The objective function minimizes the Maximum Mean Discrepancy (MMD) between the joint distributions of simulated and observed standardized variables:
\begin{equation*}
    \text{Loss} = \mathcal{L}_{\text{MMD}}(X_{\text{sim}}, X_{\text{obs}}) + \lambda_{\text{dist}} \mathcal{L}_{\text{dist}} + \lambda_{\text{slpf}} \mathcal{L}_{\text{slpf}} + \lambda_{\text{var}} \mathcal{L}_{\text{var}}
\end{equation*}
where:
\begin{itemize}
    \item \textbf{MMD Loss:} Measures discrepancy in the Yield distribution
    \item \textbf{Cultivar Distance Regularization ($\mathcal{L}_{\text{dist}}$):} The average Euclidean distance of the sampled coordinates to the nearest real cultivar in the catalog, preventing probability mass from shifting into empty space.
    \item \textbf{SLPF Regularization ($\mathcal{L}_{\text{slpf}}$):} Penalizes the soil fertility factor $\text{SLPF}$ moving away from 1.0 using $(1 - \text{SLPF})^2$. This regularization term improves the stability of the optimization process, and it privileges solutions where the nutrient dynamics considered in the crop model are enough to reproduce the observed yield distribution given the soil input. 
    \item \textbf{Variance Collapse Penalty ($\mathcal{L}_{\text{var}}$):} Prevents the variance of the cultivar distribution from collapsing to zero by penalizing the inverse variance: $\frac{1}{\sigma_{\text{yield}}^2} + \frac{1}{\sigma_{\text{los}}^2}$.
\end{itemize}
During the calibration process, we set $\lambda_{\text{dist}}$, $\lambda_{\text{slpf}}$ , and $\lambda_{\text{var}}$ to 1.0, 1.0, and 0.1 respectively. The data training and test partition used was the same as that used for the CGNN training. 

\subsection{Model setup}
Planting dates are defined at random from the empirical planting distribution, spanning between November and March, with a peak on December. The model is initialized 90 days before planting at field capacity; this allows the water balance to stabilize for the moment of planting. Rainfed conditions are simulated, and standard Maize planting parameters from the DSSAT experimental files are used. Soil profiles are constructed using \citet{Han.2019} soil profiles as a base, adjusting the physical and chemical parameters at each location using the iSDA Soil profile information \citep{Hengl2021-lm}. The missing soil hydrodynamic parameters were estimated using soil physical properties with the Rosetta pedotransfer model \citep{Zhang.2017} and the van Genuchten equation \citep{vanGenuchten.1980}. Urea was the asumed the N-Fertilizer input, and Diammonium Phosphate (DAP) the NP-Fertilizer input. If NP-Fertilizer is used, it is only used at the first application, for the subsequent applications only N-Fertilizer is used.

\subsection{Calibration Results}

\begin{table}[ht!]
    \centering
    \caption{Best-fit Calibrated Parameters.}
    \label{tab:calibrated_crop_parameters}
    \begin{tabular}{lp{4cm}r}
        \hline
        \textbf{Parameter} & \textbf{Description} & \textbf{Value} \\ \hline
        \raggedright$\text{SLPF}$ & \raggedright Soil fertility factor & $1.000$ \\
        $\mu_{\text{yield}}$ & \raggedright Calibrated cultivar yield potential mean (std.) & $1.393$ \\
        $\mu_{\text{los}}$ & \raggedright Calibrated cultivar time to harvest mean (std.) & $-1.183$ \\
        $\sigma_{\text{yield}}$ & \raggedright Calibrated cultivar yield potential standard deviation & $1.500$ \\
        $\sigma_{\text{los}}$ & \raggedright Calibrated cultivar time to harvest standard deviation & $1.031$ \\
        $\rho$ & \raggedright Calibrated correlation between yield and time to harvest & $-0.900$ \\ \hline
    \end{tabular}
\end{table}

\begin{figure}
    \centering
    \includegraphics[width=0.9\linewidth]{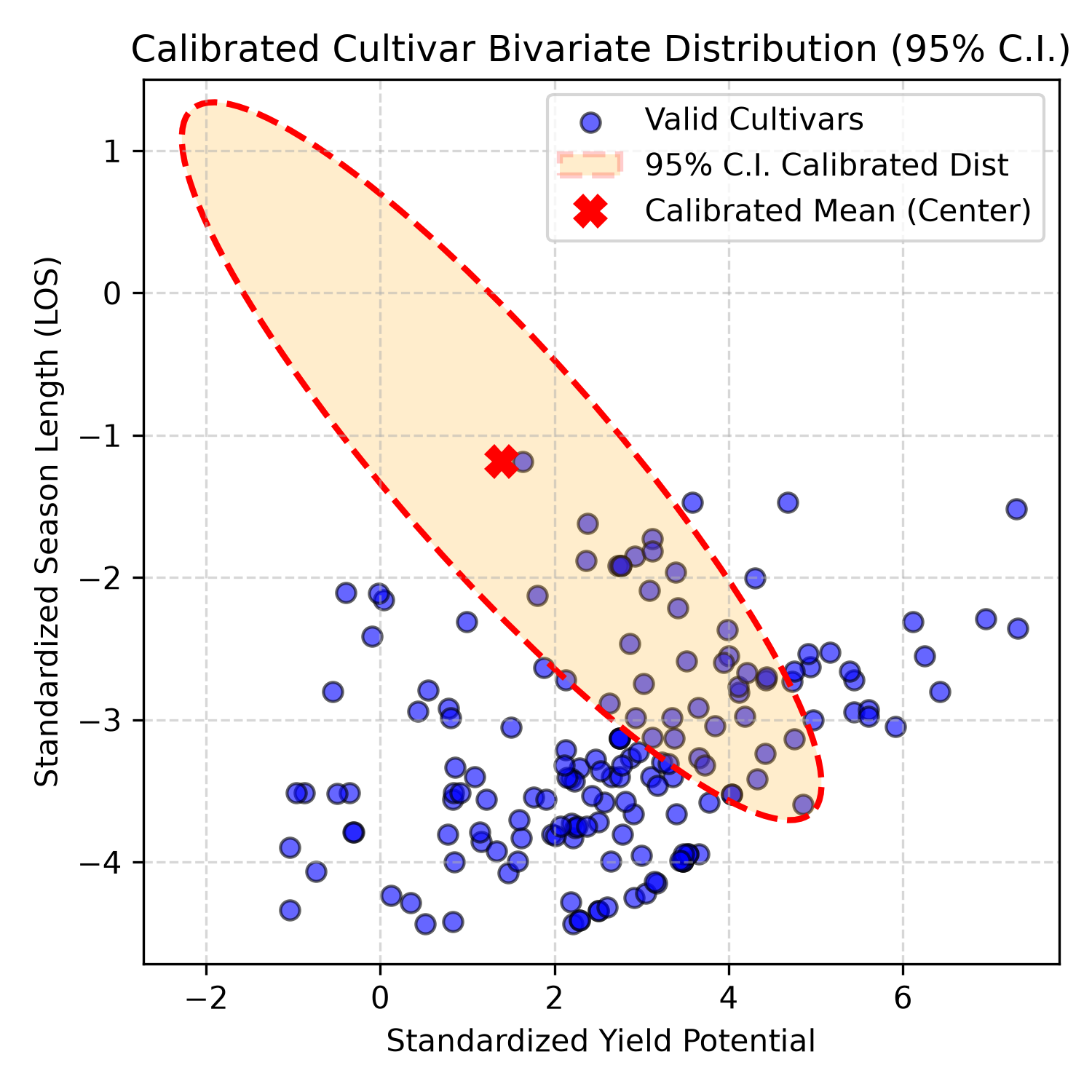}
    \caption{Calibrated cultivar space. Each point is one DSSAT cultivar. The shadowed area encloses the cultivars that live within the 95\% confidence interval of the calibrated cultivar distribution.}
    \label{fig:cultivar-distribution}
\end{figure}

The optimization routine was executed for $100$ iterations using $12$ parallel cores for batch DSSAT simulations. The algorithm successfully converged to the parameters shown in Table~\ref{tab:calibrated_crop_parameters}.

A strong negative correlation between standardized yield and season length was identified. This is consistent with agricultural dynamics where shorter-season varieties must possess higher yield potential to compensate for shorter growing periods. Figure~\ref{fig:cultivar-distribution} illustrates the calibrated cultivar distribution in the cultivar space representation.

\bibliography{aaai2027}

@article{rubin.1974,
  title={Estimating causal effects of treatments in randomized and nonrandomized studies},
  author={Rubin, Donald B},
  journal={Journal of Educational Psychology},
  volume={66},
  number={5},
  pages={688--701},
  year={1974},
  publisher={American Psychological Association}
}

@article{Mncube.2024,
   author = {Mncube, Temnotfo L. and Phiri, Ethel E. and Mothapo, Palesa N. and Rugare, Joyful T. and Pieterse, Petrus J. and Mloza-Banda, Henry R.},
   title = {Characterising Productivity Factors Affecting Maize (Zea mays) Production in a Smallholder Crop-Livestock System},
   journal = {Agricultural Research},
   volume = {13},
   number = {1},
   pages = {124-136},
   ISSN = {2249-7218},
   DOI = {10.1007/s40003-023-00674-7},
   url = {https://doi.org/10.1007/s40003-023-00674-7},
   year = {2024},
   type = {Journal Article}
}

@Article{Awio.2022,
AUTHOR = {Awio, Thomas and Senthilkumar, Kalimuthu and Dimkpa, Christian O. and Otim-Nape, George William and Struik, Paul C. and Stomph, Tjeerd Jan},
TITLE = {Yields and Yield Gaps in Lowland Rice Systems and Options to Improve Smallholder Production},
JOURNAL = {Agronomy},
VOLUME = {12},
YEAR = {2022},
NUMBER = {3},
ARTICLE-NUMBER = {552},
URL = {https://www.mdpi.com/2073-4395/12/3/552},
ISSN = {2073-4395},
DOI = {10.3390/agronomy12030552}
}

@article{Chianu.2012,
   author = {Chianu, Jonas N. and Chianu, Justina N. and Mairura, Franklin},
   title = {Mineral fertilizers in the farming systems of sub-Saharan Africa. A review},
   journal = {Agronomy for Sustainable Development},
   volume = {32},
   number = {2},
   pages = {545-566},
   ISSN = {1773-0155},
   DOI = {10.1007/s13593-011-0050-0},
   year = {2012},
   type = {Journal Article}
}

@article{Kakimoto.2022,
   author = {Kakimoto, Shunkei and Mieno, Taro and Tanaka, Takashi S. T. and Bullock, David S.},
   title = {Causal forest approach for site-specific input management via on-farm precision experimentation},
   journal = {Computers and Electronics in Agriculture},
   volume = {199},
   ISSN = {01681699},
   DOI = {10.1016/j.compag.2022.107164},
   year = {2022},
   type = {Journal Article}
}

@article{Quintero.2025,
   author = {Quintero, Diego and Mishra, Vikalp and Limaye, Ashutosh S. and van Abel, Nicole and Bright Ross, Julius and Rashid, Arif},
   title = {Bayesian calibration of management practices for a crop model implemented in a subsistence farming region},
   journal = {European Journal of Agronomy},
   volume = {164},
   ISSN = {11610301},
   DOI = {10.1016/j.eja.2025.127524},
   year = {2025},
   type = {Journal Article}
}

@article{Chivenge.2022,
   author = {Chivenge, P. and Zingore, S. and Ezui, K. S. and Njoroge, S. and Bunquin, M. A. and Dobermann, A. and Saito, K.},
   title = {Progress in research on site-specific nutrient management for smallholder farmers in sub-Saharan Africa},
   journal = {Field Crops Res},
   volume = {281},
   pages = {108503},
   ISSN = {0378-4290 (Print)
1872-6852 (Electronic)
0378-4290 (Linking)},
   DOI = {10.1016/j.fcr.2022.108503},
   year = {2022},
   type = {Journal Article}
}

@article{Duflo.2011,
   author = {Duflo, Esther and Kremer, Michael and Robinson, Jonathan},
   title = {Nudging Farmers to Use Fertilizer: Theory and Experimental Evidence from Kenya},
   journal = {American Economic Review},
   volume = {101},
   number = {6},
   pages = {2350-2390},
   ISSN = {0002-8282},
   DOI = {10.1257/aer.101.6.2350},
   year = {2011},
   type = {Journal Article}
}

@article{Jayne.2013,
   author = {Jayne, T. S. and Rashid, Shahidur},
   title = {Input subsidy programs in sub‐Saharan Africa: a synthesis of recent evidence},
   journal = {Agricultural Economics},
   volume = {44},
   number = {6},
   pages = {547-562},
   ISSN = {0169-5150
1574-0862},
   DOI = {10.1111/agec.12073},
   year = {2013},
   type = {Journal Article}
}

@article{Marenya.2009,
   author = {Marenya, Paswel P. and Barrett, Christopher B.},
   title = {Soil quality and fertilizer use rates among smallholder farmers in western Kenya},
   journal = {Agricultural Economics},
   volume = {40},
   number = {5},
   pages = {561-572},
   ISSN = {0169-5150
1574-0862},
   DOI = {10.1111/j.1574-0862.2009.00398.x},
   year = {2009},
   type = {Journal Article}
}

@misc{Goudet.2018,
      title={Causal Generative Neural Networks}, 
      author={Olivier Goudet and Diviyan Kalainathan and Philippe Caillou and Isabelle Guyon and David Lopez-Paz and Michèle Sebag},
      year={2018},
      eprint={1711.08936},
      archivePrefix={arXiv},
      primaryClass={stat.ML},
      url={https://arxiv.org/abs/1711.08936}, 
}

@misc{Nie.2021,
      title={VCNet and Functional Targeted Regularization For Learning Causal Effects of Continuous Treatments}, 
      author={Lizhen Nie and Mao Ye and Qiang Liu and Dan Nicolae},
      year={2021},
      eprint={2103.07861},
      archivePrefix={arXiv},
      primaryClass={cs.LG},
      url={https://arxiv.org/abs/2103.07861}, 
}

@article{Hill.2011,
  title = {Bayesian Nonparametric Modeling for Causal Inference},
  volume = {20},
  ISSN = {1537-2715},
  url = {http://dx.doi.org/10.1198/jcgs.2010.08162},
  DOI = {10.1198/jcgs.2010.08162},
  number = {1},
  journal = {Journal of Computational and Graphical Statistics},
  publisher = {Informa UK Limited},
  author = {Hill,  Jennifer L.},
  year = {2011},
  month = Jan,
  pages = {217–240}
}

@article{Machado.2026,
  title = {A large-scale,  yield-only approach for DSSAT-CROPGRO cultivar parameter calibration},
  volume = {241},
  ISSN = {0168-1699},
  url = {http://dx.doi.org/10.1016/j.compag.2025.111263},
  DOI = {10.1016/j.compag.2025.111263},
  journal = {Computers and Electronics in Agriculture},
  publisher = {Elsevier BV},
  author = {Machado,  Arthur Borges Bringel and Dias,  Henrique Boriolo and Ferreira,  Thiago Berton and Pavan,  Willingthon and de Borja Reis,  André Fróes},
  year = {2026},
  month = Feb,
  pages = {111263}
}

@misc{Colangelo.2020,
      title={Double Debiased Machine Learning Nonparametric Inference with Continuous Treatments}, 
      author={Kyle Colangelo and Ying-Ying Lee},
      year={2023},
      eprint={2004.03036},
      archivePrefix={arXiv},
      primaryClass={econ.EM},
      url={https://arxiv.org/abs/2004.03036}, 
}

@article{Wang.2026,
   author = {Wang, Yingrong and Li, Haoxuan and Zhu, Minqin and Wu, Anpeng and Li, Baohong and Yin, Keting and Xiong, Ruoxuan and Wu, Fei and Kuang, Kun},
   title = {Causal Inference with Complex Treatments: A Survey},
   journal = {ACM Computing Surveys},
   volume = {58},
   number = {9},
   pages = {1-36},
   ISSN = {0360-0300
1557-7341},
   DOI = {10.1145/3789499},
   year = {2026},
   type = {Journal Article}
}

@article{Weinstein.2013,
  title = {The Cancer Genome Atlas Pan-Cancer analysis project},
  volume = {45},
  ISSN = {1546-1718},
  url = {http://dx.doi.org/10.1038/ng.2764},
  DOI = {10.1038/ng.2764},
  number = {10},
  journal = {Nature Genetics},
  publisher = {Springer Science and Business Media LLC},
  author = {Weinstein,  John N and Collisson,  Eric A and Mills,  Gordon B and Shaw,  Kenna R Mills and Ozenberger,  Brad A and Ellrott,  Kyle and Shmulevich,  Ilya and Sander,  Chris and Stuart,  Joshua M},
  year = {2013},
  pages = {1113–1120}
}

@article{Johnson.2016,
  title = {MIMIC-III,  a freely accessible critical care database},
  volume = {3},
  ISSN = {2052-4463},
  url = {http://dx.doi.org/10.1038/sdata.2016.35},
  DOI = {10.1038/sdata.2016.35},
  number = {1},
  journal = {Scientific Data},
  publisher = {Springer Science and Business Media LLC},
  author = {Johnson,  Alistair E.W. and Pollard,  Tom J. and Shen,  Lu and Lehman,  Li-wei H. and Feng,  Mengling and Ghassemi,  Mohammad and Moody,  Benjamin and Szolovits,  Peter and Anthony Celi,  Leo and Mark,  Roger G.},
  year = {2016},
}

@inproceedings{Schroder.2025,
 author = {Schr\"{o}der, Maresa and Frauen, Dennis and Schweisthal, Jonas and Hess, Konstantin and Melnychuk, Valentyn and Feuerriegel, Stefan},
 booktitle = {Advances in Neural Information Processing Systems},
 editor = {D. Belgrave and C. Zhang and H. Lin and R. Pascanu and P. Koniusz and M. Ghassemi and N. Chen},
 pages = {1500--1539},
 publisher = {Curran Associates, Inc.},
 title = {Conformal Prediction for Causal Effects of Continuous Treatments},
 url = {https://proceedings.neurips.cc/paper_files/paper/2025/file/02435e97d53c423a68622cb3c42403fd-Paper-Conference.pdf},
 volume = {38},
 year = {2025}
}

@inproceedings{Kuzmanovic.2024,
  series = {KDD ’24},
  title = {Causal Machine Learning for Cost-Effective Allocation of Development Aid},
  url = {http://dx.doi.org/10.1145/3637528.3671551},
  DOI = {10.1145/3637528.3671551},
  booktitle = {Proceedings of the 30th ACM SIGKDD Conference on Knowledge Discovery and Data Mining},
  publisher = {ACM},
  author = {Kuzmanovic,  Milan and Frauen,  Dennis and Hatt,  Tobias and Feuerriegel,  Stefan},
  year = {2024},
  month = Aug,
  pages = {5283–5294},
  collection = {KDD ’24}
}

@article{Schwab.2020,
  title = {Learning Counterfactual Representations for Estimating Individual Dose-Response Curves},
  volume = {34},
  ISSN = {2159-5399},
  url = {http://dx.doi.org/10.1609/aaai.v34i04.6014},
  DOI = {10.1609/aaai.v34i04.6014},
  number = {04},
  journal = {Proceedings of the AAAI Conference on Artificial Intelligence},
  publisher = {Association for the Advancement of Artificial Intelligence (AAAI)},
  author = {Schwab,  Patrick and Linhardt,  Lorenz and Bauer,  Stefan and Buhmann,  Joachim M. and Karlen,  Walter},
  year = {2020},
  month = Apr,
  pages = {5612–5619}
}

@inbook{Chu.2023,
  title = {Causal Effect Estimation: Recent Progress,  Challenges,  and Opportunities},
  ISBN = {9783031350511},
  url = {http://dx.doi.org/10.1007/978-3-031-35051-1_5},
  DOI = {10.1007/978-3-031-35051-1_5},
  booktitle = {Machine Learning for Causal Inference},
  publisher = {Springer International Publishing},
  author = {Chu,  Zhixuan and Li,  Sheng},
  year = {2023},
  pages = {79–100}
}

@inproceedings{Bica.2020,
 author = {Bica, Ioana and Jordon, James and van der Schaar, Mihaela},
 booktitle = {Advances in Neural Information Processing Systems},
 editor = {H. Larochelle and M. Ranzato and R. Hadsell and M.F. Balcan and H. Lin},
 pages = {16434--16445},
 publisher = {Curran Associates, Inc.},
 title = {Estimating the Effects of Continuous-valued Interventions using Generative Adversarial Networks},
 url = {https://proceedings.neurips.cc/paper_files/paper/2020/file/bea5955b308361a1b07bc55042e25e54-Paper.pdf},
 volume = {33},
 year = {2020}
}

@article{
    Liu.2024,
    author = {Qiao Liu  and Zhongren Chen  and Wing Hung Wong },
    title = {An encoding generative modeling approach to dimension reduction and covariate adjustment in causal inference with observational studies},
    journal = {Proceedings of the National Academy of Sciences},
    volume = {121},
    number = {23},
    pages = {e2322376121},
    year = {2024},
    doi = {10.1073/pnas.2322376121},
}

@inproceedings{Curth.2021,
  title={Really Doing Great at Estimating CATE? A Critical Look at ML Benchmarking Practices in Treatment Effect Estimation},
  author={Alicia Curth and David Svensson and James Weatherall and Mihaela van der Schaar},
  booktitle={NeurIPS Datasets and Benchmarks},
  year={2021},
  url={https://api.semanticscholar.org/CorpusID:244906601}
}

@misc{Neal.2020,
  title={RealCause: Realistic Causal Inference Benchmarking}, 
  author={Brady Neal and Chin-Wei Huang and Sunand Raghupathi},
  year={2021},
  eprint={2011.15007},
  archivePrefix={arXiv},
  primaryClass={cs.LG},
  url={https://arxiv.org/abs/2011.15007}, 
}

@article{Zhu.2024,
  title = {Contrastive Balancing Representation Learning for Heterogeneous Dose-Response Curves Estimation},
  volume = {38},
  ISSN = {2159-5399},
  url = {http://dx.doi.org/10.1609/aaai.v38i15.29663},
  DOI = {10.1609/aaai.v38i15.29663},
  number = {15},
  journal = {Proceedings of the AAAI Conference on Artificial Intelligence},
  publisher = {Association for the Advancement of Artificial Intelligence (AAAI)},
  author = {Zhu,  Minqin and Wu,  Anpeng and Li,  Haoxuan and Xiong,  Ruoxuan and Li,  Bo and Yang,  Xiaoqing and Qin,  Xuan and Zhen,  Peng and Guo,  Jiecheng and Wu,  Fei and Kuang,  Kun},
  year = {2024},
  month = Mar,
  pages = {17175–17183}
}

@misc{Cinelli.2025,
      title={Challenges in Statistics: A Dozen Challenges in Causality and Causal Inference}, 
      author={Carlos Cinelli and Avi Feller and Guido Imbens and Edward Kennedy and Sara Magliacane and Jose Zubizarreta},
      year={2025},
      eprint={2508.17099},
      archivePrefix={arXiv},
      primaryClass={stat.ME},
      url={https://arxiv.org/abs/2508.17099}, 
}

@inproceedings{Poinsot.2025,
    author = {Poinsot, Audrey and Panayiotou, Panayiotis and Leite, Alessandro and Chesneau, Nicolas and \c{S}im\c{s}ek, \"{O}zg\"{u}r and Schoenauer, Marc},
    title = {Position: causal machine learning requires rigorous synthetic experiments for broader adoption},
    year = {2025},
    publisher = {JMLR.org},
    booktitle = {Proceedings of the 42nd International Conference on Machine Learning},
    articleno = {3306},
    numpages = {21},
    location = {Vancouver, Canada},
    series = {ICML'25}
}

@misc{Chauhan.2025,
  title = {Beyond Correlations: The Necessity and the Challenges of Causal AI},
  url = {http://dx.doi.org/10.36227/techrxiv.175554759.96327720/v2},
  DOI = {10.36227/techrxiv.175554759.96327720/v2},
  publisher = {Institute of Electrical and Electronics Engineers (IEEE)},
  author = {Chauhan,  Vinod Kumar and Dhami,  Devendra Singh and Gao,  Boyan and Wang,  Xin and Clifton,  Lei and Clifton,  David A.},
  year = {2025},
}

@misc{Amad.2025,
      title={Improving the Generation and Evaluation of Synthetic Data for Downstream Medical Causal Inference}, 
      author={Harry Amad and Zhaozhi Qian and Dennis Frauen and Julianna Piskorz and Stefan Feuerriegel and Mihaela van der Schaar},
      year={2025},
      eprint={2510.18768},
      archivePrefix={arXiv},
      primaryClass={cs.LG},
      url={https://arxiv.org/abs/2510.18768}, 
}

@misc{panayiotou.2026,
      title={CausalProfiler: Generating Synthetic Benchmarks for Rigorous and Transparent Evaluation of Causal Machine Learning}, 
      author={Panayiotis Panayiotou and Audrey Poinsot and Alessandro Leite and Nicolas Chesneau and Marc Schoenauer and Özgür Şimşek},
      year={2026},
      eprint={2511.22842},
      archivePrefix={arXiv},
      primaryClass={cs.LG},
      url={https://arxiv.org/abs/2511.22842}, 
}

@article{Johnston.2023,
    title = {Comparison of machine learning methods emulating process driven crop models},
    journal = {Environmental Modelling \& Software},
    volume = {162},
    pages = {105634},
    year = {2023},
    issn = {1364-8152},
    doi = {doi.org/10.1016/j.envsoft.2023.105634},
    author = {David B. Johnston and Keith G. Pembleton and Neil I. Huth and Ravinesh C. Deo},
}

@inproceedings{Gideon.2025,
  title={CausalRivers - Scaling up benchmarking of causal discovery for real-world time-series},
  author={Gideon, Stein and Maha, Shadaydeh and Jan, Blunk and Niklas, Penzel and Joachim, Denzler},
  booktitle={The Thirteenth International Conference on Learning Representations},
  year={2025},
  url={https://openreview.net/forum?id=wmV4cIbgl6}
}

@Article{Ambali.2021,
    AUTHOR = {Ambali, Omotuyole Isiaka and Areal, Francisco Jose and Georgantzis, Nikolaos},
    TITLE = {On Spatially Dependent Risk Preferences: The Case of Nigerian Farmers},
    JOURNAL = {Sustainability},
    VOLUME = {13},
    YEAR = {2021},
    NUMBER = {11},
    ARTICLE-NUMBER = {5943},
    ISSN = {2071-1050},
    DOI = {10.3390/su13115943}
}

@article{Tirkaso.2022,
    author = {Tirkaso, Wondmagegn and Hailu, Atakelty},
    title = {Does neighborhood matter? Spatial proximity and farmers’ technical efficiency},
    journal = {Agricultural Economics},
    volume = {53},
    number = {3},
    pages = {374-386},
    doi = {10.1111/agec.12702},
    year = {2022}
}

@article{Burke.2008,
      recid = {54560},
      author = {Burke, William J. and Jayne, Thomas S.},
      title = {Spatial Disadvantages or Spatial Poverty Traps: Household  Evidence from Rural Kenya.},
      series = {International Development Working Paper},
      pages = {42},
      year = {2008},
      doi = {10.22004/ag.econ.54560},
      journal = {Food Security International Development Working Papers}
}

@article{Rammelt.2017,
   author = {Rammelt, Crelis and van Schie, Maarten and Tegabu, Fredu and Leung, Maggi},
   title = {Vaguely Right or Exactly Wrong: Measuring the (Spatial) Distribution of Land Resources, Income and Wealth in Rural Ethiopia},
   journal = {Sustainability},
   volume = {9},
   number = {6},
   ISSN = {2071-1050},
   DOI = {10.3390/su9060962},
   year = {2017},
   type = {Journal Article}
}

@article{Kamwoo.2022,
   author = {Lee, Kamwoo and Braithwaite, Jeanine},
   title = {High-resolution poverty maps in Sub-Saharan Africa},
   journal = {World Development},
   volume = {159},
   ISSN = {0305750X},
   DOI = {10.1016/j.worlddev.2022.106028},
   year = {2022},
   type = {Journal Article}
}

@ARTICLE{Olier2023-fr,
  title     = "Causal inference and observational data",
  author    = "Olier, Ivan and Zhan, Yiqiang and Liang, Xiaoyu and Volovici,
               Victor",
  journal   = "BMC Med. Res. Methodol.",
  publisher = "Springer Science and Business Media LLC",
  volume    =  23,
  number    =  1,
  pages     = "227",
  year      =  2023,
  DOI = {10.1186/s12874-023-02058-5}
}

@article{GILLER2011191,
    title = {Communicating complexity: Integrated assessment of trade-offs concerning soil fertility management within African farming systems to support innovation and development},
    author = {K.E. Giller and P. Tittonell and M.C. Rufino and M.T. {van Wijk} and S. Zingore and P. Mapfumo and S. Adjei-Nsiah and M. Herrero and R. Chikowo and M. Corbeels and E.C. Rowe and F. Baijukya and A. Mwijage and J. Smith and E. Yeboah and W.J. {van der Burg} and O.M. Sanogo and M. Misiko and N. {de Ridder} and S. Karanja and C. Kaizzi and J. K’ungu and M. Mwale and D. Nwaga and C. Pacini and B. Vanlauwe},
    journal = {Agricultural Systems},
    volume = {104},
    number = {2},
    pages = {191-203},
    year = {2011},
    issn = {0308-521X},
    doi = {10.1016/j.agsy.2010.07.002},
}

@ARTICLE{Oyinbo2022831,
	author = {Oyinbo, Oyakhilomen and Chamberlin, Jordan and Abdoulaye, Tahirou and Maertens, Miet},
	title = {Digital extension, price risk, and farm performance: experimental evidence from Nigeria},
	year = {2022},
	journal = {American Journal of Agricultural Economics},
	volume = {104},
	number = {2},
	pages = {831 – 852},
	doi = {10.1111/ajae.12242},
	type = {Article},
	publication_stage = {Final},
}

@article{Chernozhukov.2018,
   author = {Chernozhukov, Victor and Chetverikov, Denis and Demirer, Mert and Duflo, Esther and Hansen, Christian and Newey, Whitney and Robins, James},
   title = {Double/debiased machine learning for treatment and structural parameters},
   journal = {The Econometrics Journal},
   volume = {21},
   number = {1},
   pages = {C1-C68},
   ISSN = {1368-4221
1368-423X},
   DOI = {10.1111/ectj.12097},
   year = {2018},
   type = {Journal Article}
}

@article{VascoSilva.2023,
   author = {Silva, J. V. and Heerwaarden, J. V. and Reidsma, P. and Laborte, A. G. and Tesfaye, K. and Ittersum, M. K. V.},
   title = {Big data, small explanatory and predictive power: Lessons from random forest modeling of on-farm yield variability and implications for data-driven agronomy},
   journal = {Field Crops Res},
   volume = {302},
   pages = {109063},
   ISSN = {0378-4290 (Print)
1872-6852 (Electronic)
0378-4290 (Linking)},
   DOI = {10.1016/j.fcr.2023.109063},
   url = {https://www.ncbi.nlm.nih.gov/pubmed/37840838},
   year = {2023},
   type = {Journal Article}
}

@article{Hackfort.2021,
   author = {Hackfort, Sarah},
   title = {Patterns of Inequalities in Digital Agriculture: A Systematic Literature Review},
   journal = {Sustainability},
   volume = {13},
   number = {22},
   ISSN = {2071-1050},
   DOI = {10.3390/su132212345},
   year = {2021},
   type = {Journal Article}
}

@article{Njuguna.2025,
   author = {Njuguna, Evelyne and Daum, Thomas and Birner, Regina and Mburu, John},
   title = {Silicon Savannah and smallholder farming: How can digitalization contribute to sustainable agricultural transformation in Africa?},
   journal = {Agricultural Systems},
   volume = {222},
   ISSN = {0308521X},
   DOI = {10.1016/j.agsy.2024.104180},
   year = {2025},
   type = {Journal Article}
}

@article{Mehrabi.2021,
   author = {Mehrabi, Zia and McDowell, Mollie J. and Ricciardi, Vincent and Levers, Christian and Martinez, Juan Diego and Mehrabi, Natascha and Wittman, Hannah and Ramankutty, Navin and Jarvis, Andy},
   title = {The global divide in data-driven farming},
   journal = {Nature Sustainability},
   volume = {4},
   number = {2},
   pages = {154-160},
   ISSN = {2398-9629},
   DOI = {10.1038/s41893-020-00631-0},
   year = {2021},
   type = {Journal Article}
}

@article{Tsoumas.2023,
   author = {Tsoumas, Ilias and Giannarakis, Georgios and Sitokonstantinou, Vasileios and Koukos, Alkiviadis and Loka, Dimitra and Bartsotas, Nikolaos and Kontoes, Charalampos and Athanasiadis, Ioannis},
   title = {Evaluating Digital Agriculture Recommendations with Causal Inference},
   journal = {Proceedings of the AAAI Conference on Artificial Intelligence},
   volume = {37},
   number = {12},
   pages = {14514-14522},
   ISSN = {2374-3468
2159-5399},
   DOI = {10.1609/aaai.v37i12.26697},
   year = {2023},
   type = {Journal Article}
}

@article{Wang.2025,
   author = {Wang, Lulu and Lyu, Jie and Wang, Shanshan and Zhang, Junyan},
   title = {Unveiling the influence of agricultural mechanization on greenhouse gas emission intensity: Insights from China using causal machine learning model},
   journal = {Agricultural Systems},
   volume = {226},
   ISSN = {0308521X},
   DOI = {10.1016/j.agsy.2025.104307},
   year = {2025},
   type = {Journal Article}
}

@article{Mulungu.2023,
   author = {Mulungu, Kelvin and Abro, Zewdu Ayalew and Muriithi, Wambui Beatrice and Kassie, Menale and Kidoido, Miachael and Sevgan, Subramanian and Mohamed, Samira and Tanga, Chrysantus and Khamis, Fathiya},
   title = {One size does not fit all: Heterogeneous economic impact of integrated pest management practices for mango fruit flies in Kenya—a machine learning approach},
   journal = {Journal of Agricultural Economics},
   volume = {75},
   number = {1},
   pages = {261-279},
   ISSN = {0021-857X
1477-9552},
   DOI = {10.1111/1477-9552.12550},
   year = {2023},
   type = {Journal Article}
}

@inproceedings{farmerMBA,
    title = "Digital advisory for African smallholder farming systems: towards design principles",
    author = "Jens Andersson and Mukoma Kilakila and Thomas Delaune and Rohit Pawar",
    year = "2025",
    pages = "238-240",
    editor = "Marion Casagrande and Marie-H{\'e}l{\`e}ne Jeuffroy and Gentiane Maillet",
    booktitle = "Farming System design for sustainable agrifood systems: theories and practices",
    publisher = "INRAE",
    address = "France",
}

@article{DELAUNE2025127764,
    title = {Can Sentinel-2 imagery support the identification of legume fields in maize-dominated smallholder farming systems?},
    journal = {European Journal of Agronomy},
    volume = {170},
    pages = {127764},
    year = {2025},
    issn = {1161-0301},
    doi = {10.1016/j.eja.2025.127764},
    author = {Thomas Delaune and Paolo Dal Lago and Renske Hijbeek and Katrien Descheemaeker and Robert Masolele and Jens Andersson},
}

@misc{agERA5,
  author       = {Boogaard, H. and Schubert, J. and De Wit, A. and Lazebnik, J. and Hutjes, R. and Van der Grijn, G.},
  title        = {{Agrometeorological indicators from 1979 to present derived from reanalysis}},
  year         = {2020},
  publisher    = {Copernicus Climate Change Service (C3S) Climate Data Store (CDS)},
  doi          = {10.24381/cds.6c68c9bb},
}

@ARTICLE{Hengl2021-lm,
  title     = "African soil properties and nutrients mapped at 30 m spatial resolution using two-scale ensemble machine learning",
  author    = "Hengl, Tomislav and Miller, Matthew A E and Kri{\v z}an, Josip
               and Shepherd, Keith D and Sila, Andrew and Kilibarda, Milan and
               Antonijevi{\'c}, Ognjen and Glu{\v s}ica, Luka and Dobermann,
               Achim and Haefele, Stephan M and McGrath, Steve P and Acquah,
               Gifty E and Collinson, Jamie and Parente, Leandro and
               Sheykhmousa, Mohammadreza and Saito, Kazuki and Johnson,
               Jean-Martial and Chamberlin, Jordan and Silatsa, Francis B T and
               Yemefack, Martin and Wendt, John and MacMillan, Robert A and
               Wheeler, Ichsani and Crouch, Jonathan",
  journal   = "Sci. Rep.",
  publisher = "Springer Science and Business Media LLC",
  volume    =  11,
  number    =  1,
  pages     = "6130",
  month     =  mar,
  year      =  2021,
  DOI = {10.1038/s41598-021-85639-y}
}

@ARTICLE{Iablonovski.2024,
    AUTHOR={Iablonovski, Guilherme  and Drumm, Eamon  and Fuller, Grayson  and Lafortune, Guillaume },
    TITLE={A global implementation of the rural access index},
    JOURNAL={Frontiers in Remote Sensing},
    VOLUME={Volume 5 - 2024},
    YEAR={2024},
    DOI={10.3389/frsen.2024.1375476},
    ISSN={2673-6187},
}

@inbook{Hoogenboom.2019,
   author = {Hoogenboom, Gerrit and Porter, Cheryl H. and Boote, Kenneth J. and Shelia, Vakhtang and Wilkens, Paul W. and Singh, Upendra and White, Jeffrey W. and Asseng, Senthold and Lizaso, Jon I. and Moreno, L. Patricia and Pavan, Willingthon and Ogoshi, Richard and Hunt, L. Anthony and Tsuji, Gordon Y. and Jones, James W.},
   title = {The DSSAT crop modeling ecosystem},
   booktitle = {Advances in crop modelling for a sustainable agriculture},
   series = {Burleigh Dodds Series in Agricultural Science},
   publisher = {Burleigh Dodds Science Publishing},
   pages = {173-216},
   ISBN = {9781786762405},
   DOI = {10.19103/as.2019.0061.10},
   year = {2019},
   type = {Book Section}
}

@ARTICLE{Asamoah2024-ku,
  title     = "Random forest machine learning for maize yield and agronomic
               efficiency prediction in Ghana",
  author    = "Asamoah, Eric and Heuvelink, Gerard B M and Chairi, Ikram and
               Bindraban, Prem S and Logah, Vincent",
  journal   = "Heliyon",
  publisher = "Elsevier BV",
  volume    =  10,
  number    =  17,
  pages     = "e37065",
  month     =  sep,
  year      =  2024,
  DOI = {10.1016/j.heliyon.2024.e37065}
}

@article{Abera.2022, 
    title={A data-mining approach for developing site-specific fertilizer response functions across the wheat-growing environments in Ethiopia}, 
    volume={58}, 
    DOI={10.1017/S0014479722000047}, 
    journal={Experimental Agriculture}, 
    author={Abera, Wuletawu and Tamene, Lulseged and Tesfaye, Kindie and Jiménez, Daniel and Dorado, Hugo and Erkossa, Teklu and Kihara, Job and Ahmed, Jemal Seid and Amede, Tilahun and Ramirez-Villegas, Julian}, 
    year={2022}, 
    pages={e9}
}

@misc{Bao.2026,
      title={Feasible Dose-Response Curves for Continuous Treatments Under Positivity Violations}, 
      author={Han Bao and Michael Schomaker},
      year={2026},
      eprint={2502.14566},
      archivePrefix={arXiv},
      primaryClass={stat.ME},
      url={https://arxiv.org/abs/2502.14566}, 
}

@article{Giannarakis.2026,
  title = {Winter wheat improves soil carbon sequestration with reduced gains in warmer climates},
  volume = {21},
  ISSN = {1748-9326},
  url = {http://dx.doi.org/10.1088/1748-9326/ae3785},
  DOI = {10.1088/1748-9326/ae3785},
  number = {2},
  journal = {Environmental Research Letters},
  publisher = {IOP Publishing},
  author = {Giannarakis,  Georgios and Sitokonstantinou,  Vasileios and Bormpoudakis,  Dimitrios and Tsoumas,  Ilias and Samarinas,  Nikiforos and Camps-Valls,  Gustau and Kontoes,  Charalampos},
  year = {2026},
  pages = {024026}
}

@misc{bengio.2013,
      title={Estimating or Propagating Gradients Through Stochastic Neurons for Conditional Computation}, 
      author={Yoshua Bengio and Nicholas Léonard and Aaron Courville},
      year={2013},
      eprint={1308.3432},
      archivePrefix={arXiv},
      primaryClass={cs.LG},
      url={https://arxiv.org/abs/1308.3432}, 
}

@misc{jang.2017,
      title={Categorical Reparameterization with Gumbel-Softmax}, 
      author={Eric Jang and Shixiang Gu and Ben Poole},
      year={2017},
      eprint={1611.01144},
      archivePrefix={arXiv},
      primaryClass={stat.ML},
      url={https://arxiv.org/abs/1611.01144}, 
}

@article{Han.2019,
    title = {Development of a 10-km resolution global soil profile dataset for crop modeling applications},
    journal = {Environmental Modelling \& Software},
    volume = {119},
    pages = {70-83},
    year = {2019},
    issn = {1364-8152},
    doi = {doi.org/10.1016/j.envsoft.2019.05.012},
    author = {Eunjin Han and Amor V.M. Ines and Jawoo Koo},
}

@article{Zhang.2017,
  title = {Weighted recalibration of the Rosetta pedotransfer model with improved estimates of hydraulic parameter distributions and summary statistics (Rosetta3)},
  volume = {547},
  ISSN = {0022-1694},
  url = {http://dx.doi.org/10.1016/j.jhydrol.2017.01.004},
  DOI = {10.1016/j.jhydrol.2017.01.004},
  journal = {Journal of Hydrology},
  publisher = {Elsevier BV},
  author = {Zhang,  Yonggen and Schaap,  Marcel G.},
  year = {2017},
  month = Apr,
  pages = {39–53}
}

@article{vanGenuchten.1980,
  title = {A Closed‐form Equation for Predicting the Hydraulic Conductivity of Unsaturated Soils},
  volume = {44},
  ISSN = {1435-0661},
  url = {http://dx.doi.org/10.2136/sssaj1980.03615995004400050002x},
  DOI = {10.2136/sssaj1980.03615995004400050002x},
  number = {5},
  journal = {Soil Science Society of America Journal},
  publisher = {Wiley},
  author = {van Genuchten,  M. Th.},
  year = {1980},
  pages = {892–898}
}

@article{addai.2022,
    author = {Addai, Kwabena Nyarko and Ng’ombe, John N. and Kaitibie, Simeon},
    title = {A Dose–Response Analysis of Rice Yield to Agrochemical Use in Ghana},
    journal = {Agriculture},
    year = {2022},
    month = sep,
    volume = {12},
    number = {10},
    pages = {1527},
    doi = {10.3390/agriculture12101527},
}

@inproceedings{vanBreugel.2023,
    author = {van Breugel, Boris and Qian, Zhaozhi and van der Schaar, Mihaela},
    title = {Synthetic data, real errors: how (not) to publish and use synthetic data},
    year = {2023},
    publisher = {JMLR.org},
    booktitle = {Proceedings of the 40th International Conference on Machine Learning},
    articleno = {1448},
    numpages = {16},
    location = {Honolulu, Hawaii, USA},
    series = {ICML'23}
}

@InProceedings{Bach.2024,
  title = 	 {Hyperparameter Tuning for Causal Inference with Double Machine Learning: A Simulation Study},
  author =       {Bach, Philipp and Schacht, Oliver and Chernozhukov, Victor and Klaassen, Sven and Spindler, Martin},
  booktitle = 	 {Proceedings of the Third Conference on Causal Learning and Reasoning},
  pages = 	 {1065--1117},
  year = 	 {2024},
  editor = 	 {Locatello, Francesco and Didelez, Vanessa},
  volume = 	 {236},
  series = 	 {Proceedings of Machine Learning Research},
  month = 	 {01--03 Apr},
  publisher =    {PMLR},
  url = 	 {https://proceedings.mlr.press/v236/bach24a.html},
}

@article{Rehkopf.2016,
  title = {The Consistency Assumption for Causal Inference in Social Epidemiology: When a Rose Is Not a Rose},
  volume = {3},
  ISSN = {2196-2995},
  DOI = {10.1007/s40471-016-0069-5},
  number = {1},
  journal = {Current Epidemiology Reports},
  publisher = {Springer Science and Business Media LLC},
  author = {Rehkopf,  David H. and Glymour,  M. Maria and Osypuk,  Theresa L.},
  year = {2016},
  month = Feb,
  pages = {63–71}
}

@article{eisenbergguyot.2025,
    author = {Eisenberg‐Guyot, Jerzy and Kezios, Katrina and Prins, Seth J. and Schwartz, Sharon},
    title = {Inconsistent consistency: evaluating the well-defined intervention assumption in applied epidemiological research},
    journal = {International Journal of Epidemiology},
    year = {2025},
    month = feb,
    volume = {54},
    number = {2},
    doi = {10.1093/ije/dyaf015},
}

\end{document}